\documentclass[conference]{IEEEtran}
\IEEEoverridecommandlockouts
\usepackage{cite}
\usepackage{amsmath,amssymb,amsfonts}
\usepackage{algorithmic}
\usepackage{graphicx}
\usepackage{textcomp}

\usepackage{booktabs}
\usepackage{multirow}
\usepackage{tikz}
\usepackage{float}
\usepackage{xcolor}  

\newcommand\blfootnote[1]{%
  \begingroup
  \renewcommand\thefootnote{}\footnote{#1}%
  \addtocounter{footnote}{-1}%
  \endgroup
}
\usetikzlibrary{shapes.geometric, arrows.meta, positioning, fit, backgrounds}
\def\BibTeX{{\rm B\kern-.05em{\sc i\kern-.025em b}\kern-.08em
    T\kern-.1667em\lower.7ex\hbox{E}\kern-.125emX}}

\usepackage{amssymb}
\begin{document}
\IEEEoverridecommandlockouts

\IEEEaftertitletext{%
    \vspace{0.5em}
    {\footnotesize
    \noindent
    \copyright~2026 IEEE.  Personal use of this material is permitted.  Permission from IEEE must be obtained for all other uses, in any current or future media, including reprinting/republishing this material for advertising or promotional purposes, creating new collective works, for resale or redistribution to servers or lists, or reuse of any copyrighted component of this work in other works.
    \par}
}

\title{Speech-LLM for Faithful Disfluency-aware L2 Transcription  \\

}
\author{\IEEEauthorblockN{Charlotte Zhu\textsuperscript{*}}
\IEEEauthorblockA{\textit{Department of Linguistics} \\
\textit{Indiana University Bloomington}\\
Bloomington, US \\
zz79@iu.edu}
\and
\IEEEauthorblockN{Ling Sun\textsuperscript{*}}
\IEEEauthorblockA{\textit{Department of Linguistics and} \\
\textit{Institute of Artificial Intelligence} \\
\textit{University of Georgia Athens}\\
Athens, US \\
Ling.Sun@uga.edu}
\and
\IEEEauthorblockN{Shuju Shi\textsuperscript{\dag}}
\IEEEauthorblockA{\textit{Department of Linguistics} \\
\textit{Indiana University Bloomington}\\
Bloomington, US \\
shi16@iu.edu}
}

\maketitle
\blfootnote{\textsuperscript{*}These authors contributed equally to this work. \textsuperscript{†}Corresponding author: shi16@iu.edu.}

\begin{abstract}
Automatic speech recognition (ASR) for second-language (L2) learner speech remains challenging, as disfluency tags such as false starts and hesitations carry diagnostic value for proficiency assessment yet are systematically suppressed by models like Whisper due to inherent post-processing behavior. 

In this work, we investigate three approaches for integrating large language models (LLMs) with speech foundation models to better preserve and recover such disfluencies: (1) a cascaded approach, in which transcripts produced by a speech foundation model alone are provided as input to an LLM; (2) a representation-based approach, in which acoustic embeddings generated by a speech foundation model serve as input to an LLM; and (3) a multimodal approach that combines both speech foundation model outputs and speech representations through a learned fusion module before passing them to the LLM. Our results show that the cascaded approach fails to improve upon the 
ASR baseline. The representation-based approach successfully recovers 
disfluency tags despite having no prior exposure to audio data, though 
at the cost of content word accuracy. The multimodal approach combines 
the strengths of both, achieving a WER of 8.8\% and surpassing 
the n-best oracle (9.6\%) while reducing disfluency tagging WER by 
51.6\% relative.

\end{abstract}


\section{Introduction} 
Automatic speech recognition (ASR) technology has become increasingly integral to language learning and assessment, yet its performance degrades significantly when applied to second-language (L2) learner speech\cite{sun2025proficiencyawareadaptationdataaugmentation,cumbalYouDontUnderstand2024a,10biasinASR}. Unlike fluent native speech, L2 speech is characterized by a range of segmental and suprasegmental deviations from target-language norms. At the segmental level, speakers frequently produce mispronunciations driven by cross-linguistic interference\cite{tu2018investigatingL1interference}, while at the suprasegmental level, speech is marked by disfluencies such as hesitations and false starts, among other phenomena (e.g., repetitions) that reflect the cognitive load of real-time production in a non-native language\cite{segalowitz2010cognitiveload}. These characteristics pose compounding challenges for ASR systems designed and trained predominantly on native, fluent speech corpora, where such patterns are rare or systematically absent\cite{trainingdatabias}. Sun et al.  further show that these challenges scale with proficiency level, where lower-proficiency learners exhibiting disproportionately higher word error rates\cite{sun2025proficiencyawareadaptationdataaugmentation}.

For L2 proficiency assessment, the target output is not a fluent transcript but a verbatim transcription that preserves disfluency events\cite{maAdaptingASRFoundation2023a}, reflecting real-time production difficulty\cite{segalowitz2010cognitiveload}. Standard ASR models, including Whisper Large\cite{pmlr-v202-radford23a}, are optimized for readable output and trained on fluent corpora, inducing systematic disfluency suppression that persists even after Low-Rank Adaptation (LoRA) fine-tuning \cite{hu2022lora} on L2 data\cite{maAdaptingASRFoundation2023a}.


Large Language Models (LLMs) offer strong language generation and reasoning capabilities that complement acoustic modeling, motivating their integration for ASR post-processing. Such integration has been explored along three paradigms. Cascaded approaches feed ASR transcripts or n-best hypotheses to an LLM for generative error correction\cite{hyporadisecascaded}, with subsequent work incorporating constrained decoding\cite{maNbestT5Robust2023cascaded} and task-activating prompting\cite{GECwithprompts} to better guide generation. Representation-based approaches bypass text entirely, injecting acoustic embeddings directly into the LLM input space\cite{representation-based}. Multimodal approaches combine both modalities, providing the LLM with acoustic representations alongside n-best hypotheses\cite{multimodalGER;speechGPT,hdmole,whisperingllama}.

Since no prior work has systematically compared all three integration paradigms for L2 disfluency tagging within a unified framework, in this work, we adapt the cross-modal framework of Whispering LLaMA\cite{whisperingllama}, integrating Whisper Large-v2\cite{pmlr-v202-radford23a} with LLaMA-3-8B-Instruct\cite{grattafiori2024llama3herdmodels} via a lightweight cross-attention adapter, and systematically investigate all three integration paradigms (cascaded, representation-based, and multimodal) within this unified architecture on the Speak \& Improve corpus\cite{knill2024speakimprovecorpus}. Our best multimodal configuration, training only 13.7M parameters with both foundation models frozen, achieves a WER of 8.8\%, surpassing both the Whisper-LoRA baseline (11.1\%) and n-best oracle (9.6\%), while reducing disfluency tagging WER by 51.6\% relative.

Our contributions are threefold: (1) we adapt a cross-modal Speech LLM framework to L2 disfluency tagging under low-resource conditions, demonstrating that acoustic grounding enables LLaMA to recover disfluency markers suppressed by Whisper, surpassing both the baseline and oracle; (2) through systematic comparison of cascaded, representation-based, and multimodal integration paradigms, we show that acoustic grounding is the key mechanism enabling disfluency recovery, while n-best hypotheses provide complementary word-level support;(3) through single-verb prompt framing analysis, we show that shifting from selection- to generation-oriented instructions has limited effect on aggregate deviation rates, indicating that acoustic grounding, not prompt constraint, is what primarily controls harmful deviation.

\section{Data}
We use the Speak \& Improve (S\&I) Corpus 2025 \cite{knill2024speakimprovecorpus}, a dataset of English speech from second language (L2) learners, collected from open spontaneous speaking tests covering Common European Framework of
Reference for Languages (CEFR) levels A2–C1 across diverse first
language (L1) backgrounds, comprising approximately 28 hours of manually transcribed training data with development and evaluation
sets of comparable size.

In general, speech disfluency includes hesitations, false starts,
repetitions, prolongations, blocks, and revisions. The S\&I Corpus
transcriptions explicitly annotate only two of these: hesitations,
marked as \texttt{(\%hesitation\%)}, and false starts, marked as
\texttt{(word-)} for an incomplete word followed by a restart. The
remaining types, such as repetitions, receive no dedicated markup and
appear as bare word sequences in the transcript. Hence, we focus only
on hesitations and false starts.


Across the full dataset, disfluency tokens constitute 5.58\% of all word tokens, with hesitations accounting for approximately 86\% of disfluency occurrences and false starts the remaining 14\%, yielding an overall hesitation-to-false-start ratio of roughly 6:1. Disfluency rates follow a clear proficiency gradient, decreasing monotonically from 8.57\% at A2 to 4.47\% at C1. This distribution reflects the inherent challenge of the dataset, particularly for lower-proficiency speakers whose speech deviates most substantially from the fluent native speech on which ASR systems are trained.


\begin{table}[ht]
\caption{Illustration of WER$_\text{clean}$, WER$_\text{full}$, and 
WER$_\text{disf}$ on an example utterance. All three metrics are computed on the \textit{same} sclite alignment and differ only in which token positions contribute to the metric's numerator and denominator.   \textcolor{red}{Red} tokens denote errors 
counted toward that metric; \textcolor{gray}{gray} tokens are excluded entirely from that metric's computation (i.e., they contribute to neither the numerator nor the denominator).}
\label{tab:wer_illustration}
\renewcommand{\arraystretch}{1.3}
\footnotesize
\centering
\resizebox{\linewidth}{!}{%
\begin{tabular}{lll}
\midrule
Ref & he he bought (\%hesitation\%) twenty (ga-) games & \\
Hyp & he bought twenty games & \\
\midrule
WER$_\text{clean}$ & 
he \textcolor{red}{he} bought \textcolor{gray}{(\%hesitation\%)} twenty \textcolor{gray}{(ga-)} games 
& $\frac{1}{5}=20\%$ \\
WER$_\text{full}$ & 
he \textcolor{red}{he} bought \textcolor{red}{(\%hesitation\%)} twenty \textcolor{red}{(ga-)} games 
& $\frac{3}{7}=42.9\%$ \\
WER$_\text{disf}$ & 
\textcolor{gray}{he he bought} \textcolor{red}{(\%hesitation\%)} \textcolor{gray}{twenty} \textcolor{red}{(ga-)} \textcolor{gray}{games} 
& $\frac{2}{2}=100\%$ \\
\bottomrule
\end{tabular}
}
\end{table}
\section{Methodology} 
\begin{figure*}[ht]
    \centering
    \includegraphics[page=1, width=0.7\textwidth, 
    trim=0.5cm 8cm 0.5cm 6cm, clip]{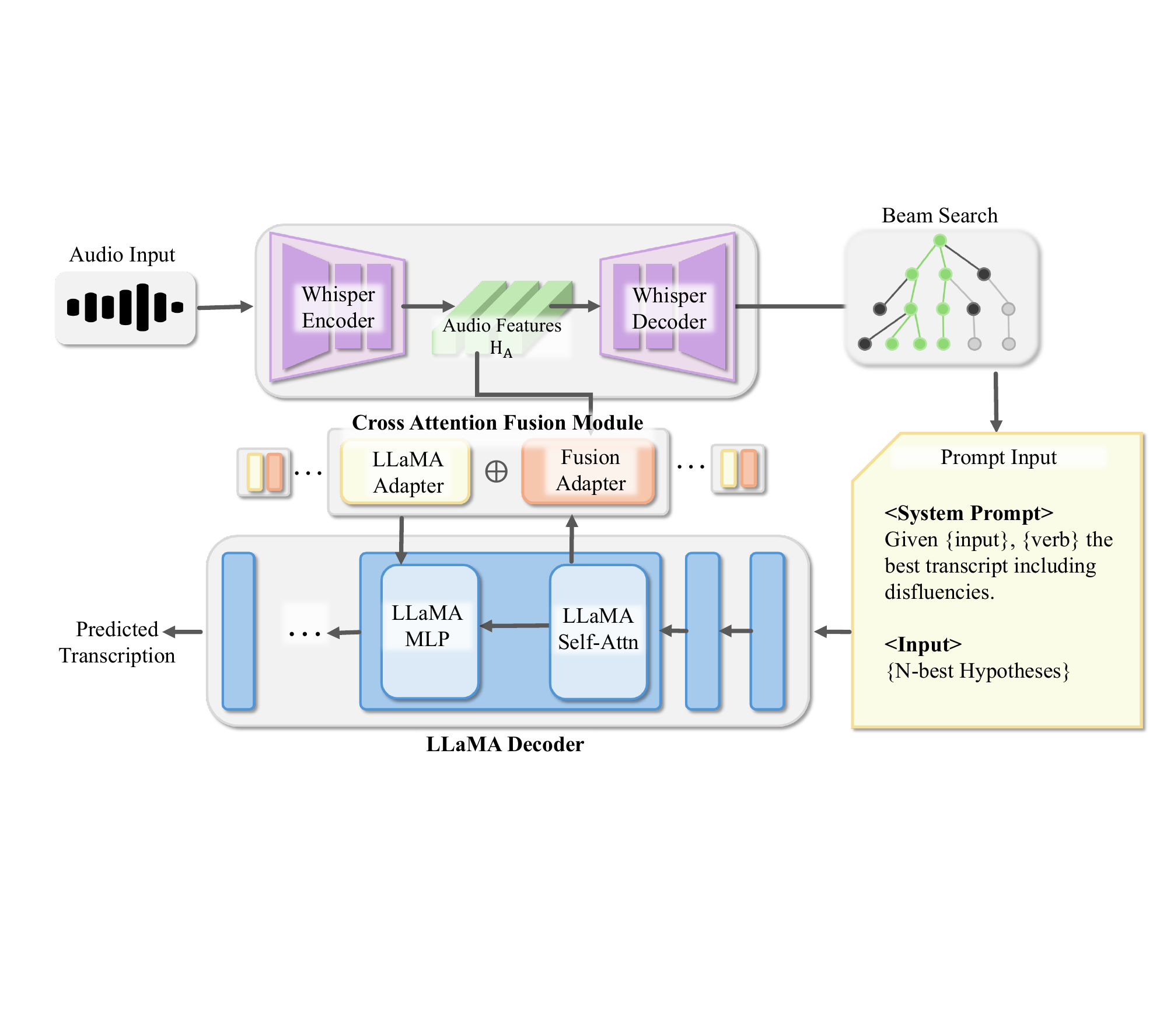}
    \caption{Overview of the cross-modal GEC framework.}
    \label{fig:overview}
\end{figure*}

\begin{figure}[ht]
    \centering
    \includegraphics[page=2, width=\columnwidth,
    trim=1cm 7cm 12cm 6.5cm, clip]{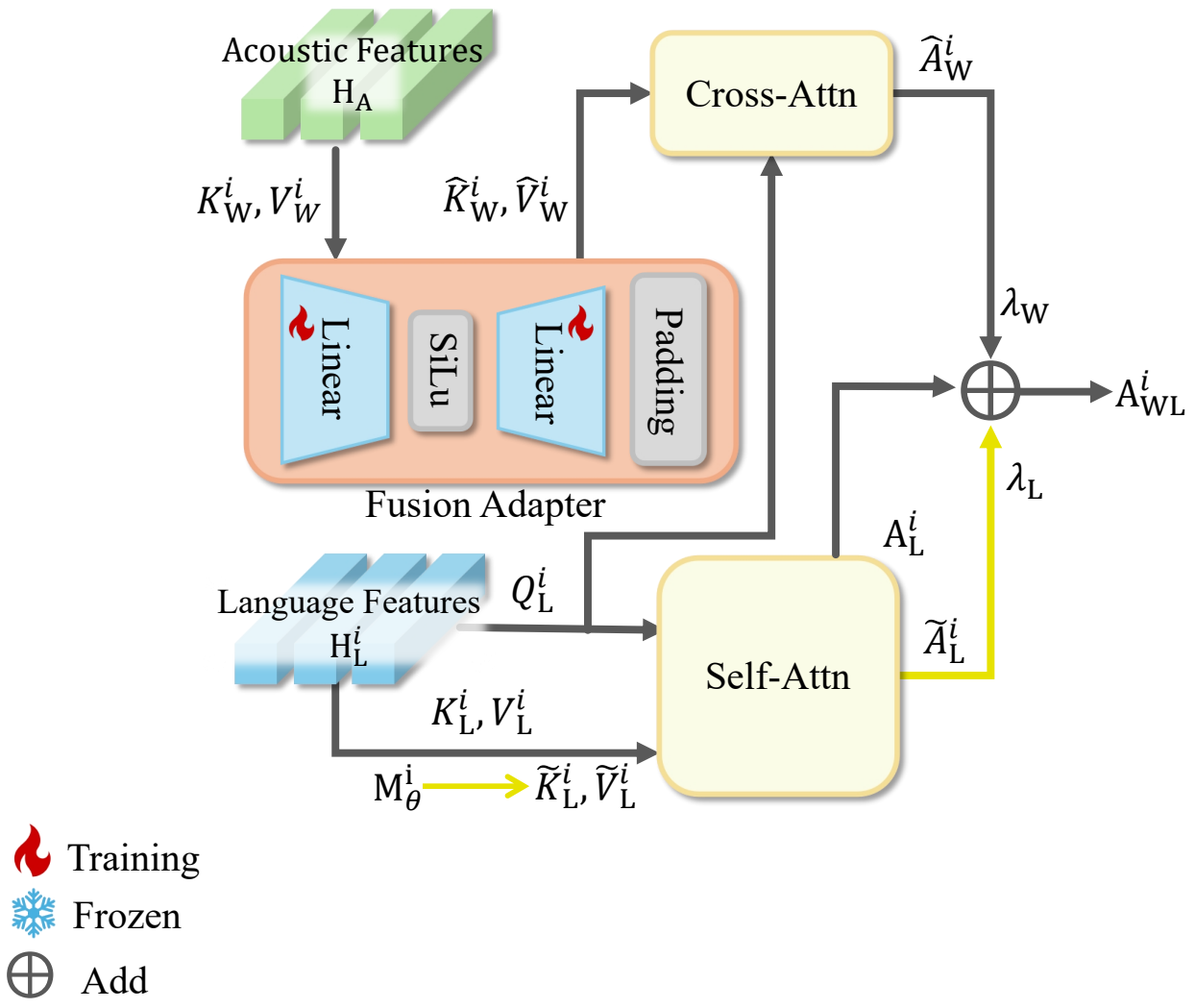}
    \caption{Detail of the Fusion Module.}
    \label{fig:fusion}
\end{figure}

\begin{figure}[h]
    \centering
    \includegraphics[page=3, width=0.9\columnwidth,
    trim=1cm 4cm 1cm 1cm, clip]{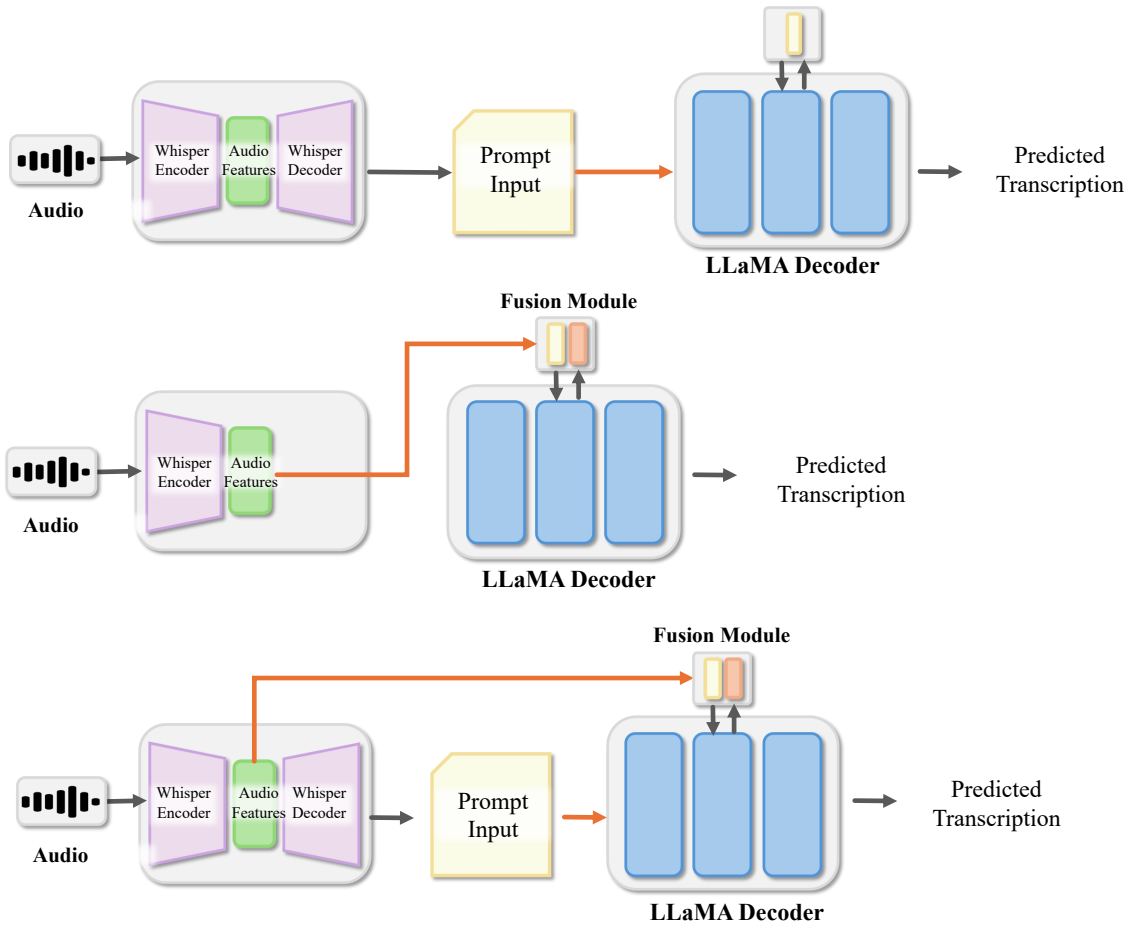}
    \caption{Three experimental conditions sharing the same 
architecture(top to bottom). \textbf{Cascaded}: n-best hypotheses passed to 
LLaMA via prompt input only. \textbf{Representation-based}: 
audio features passed to LLaMA via Fusion Module only. 
\textbf{Multimodal}: both audio features via Fusion Module and 
n-best hypotheses via prompt input passed to LLaMA.}
    \label{fig:conditions}
\end{figure}
\subsection{Baseline Systems}

We establish three baselines, all built on Whisper Large-v2~\cite{pmlr-v202-radford23a} as the underlying speech foundation model. These baselines serve as points of comparison for the Speech-LLM systems (cascaded, representation-based, and multimodal). The first is the \textbf{Whisper} model evaluated directly on the S\&I corpus. The second is \textbf{Whisper-LoRA}, obtained by fine-tuning Whisper Large-v2 on the S\&I training set using Low-Rank Adaptation (LoRA)~\cite{hu2022lora}, which serves as our primary baseline. The third is the \textbf{Oracle}, computed as the hypothesis achieving the lowest word error rate including disfluency tokens from the 10-best list per utterance generated by \textbf{Whisper-LoRA}'s beam search. Because the n-best list retains the full set of beam search candidates rather than only the top-1 output, and prior work has shown that beam search candidates beyond the top hypothesis can outperform the single-best output\cite{hdmole}, the \textbf{Oracle} represents the upper bound achievable by any system that operates by selecting or correcting within this same 10-best hypothesis space.

\subsection{Cross-Modal Integration Framework}
We adapt the cross-modal architecture of Whispering LLaMA
\cite{whisperingllama}, which was originally proposed for generative error correction, into an integration framework for disfluency-preserving transcription (Fig.~\ref{fig:overview}). Whisper Large-v2 
\cite{pmlr-v202-radford23a}, fine-tuned with LoRA \cite{hu2022lora} 
on the S\&I corpus, serves as a frozen acoustic encoder, and  
LLaMA-3-8B-Instruct \cite{grattafiori2024llama3herdmodels} serves as the 
generation model. 

At each LLaMA decoder layer $i \in \{3, \dots, N\}$ (where $N$ is the 
total number of decoder layers), the Fusion Module is inserted between 
the self-attention block and the feed-forward network (MLP), following 
the layer range adopted in \cite{whisperingllama}. (Fig.~\ref{fig:overview}).

N-best hypotheses from Whisper-LoRA beam search (beam=10) are provided as textual input via the prompt, while audio features from the frozen Whisper encoder are injected separately through the Fusion Module's cross-attention mechanism; the system prompt and user input vary by experimental condition and prompt framing strategy.


The Fusion Module 
comprises two adapters, detailed in Fig.~\ref{fig:fusion}. The \textbf{LLaMA Adapter} projects 
a learnable matrix $M^i_\theta$ into key-value pairs via LLaMA's frozen 
self-attention projections $P^i_{K,L}, P^i_{V,L}$:

\begin{equation}
\tilde{K}^i_L = P^i_{K,L}(M^i_\theta), \quad \tilde{V}^i_L = P^i_{V,L}(M^i_\theta)
\end{equation}
\begin{equation}
\tilde{A}^i_L = \text{softmax}\!\left(\frac{Q^i_L \cdot \tilde{K}^{i\,T}_L}{\sqrt{d_k}}\right)\tilde{V}^i_L
\end{equation}
The \textbf{Fusion Adapter} injects the final-layer output 
$H_A \in \mathbb{R}^{B \times 1500 \times 1280}$ of the Whisper-LoRA 
encoder via frozen Whisper decoder projections $P^i_{K,W}$, 
$P^i_{V,W}$, followed by a bottleneck (Linear--SiLU--Linear--Padding, 
$1280 \rightarrow 80 \rightarrow 1024$) to produce cross-attention 
keys and values:
\begin{equation}
    K_W^i = P_{K,W}^i(H_A), \quad V_W^i = P_{V,W}^i(H_A)
\end{equation}

The bottleneck is applied identically to both branches, expanding as:
\begin{equation}
    \hat{K}_W^i = \text{SiLU}(\text{Linear\_up}(\text{Linear\_down}(K_W^i)))
\end{equation}

\begin{equation}
    \hat{V}_W^i = \text{SiLU}(\text{Linear\_up}(\text{Linear\_down}(V_W^i)))
\end{equation}

\begin{equation}
    \hat{A}_W^i = \text{softmax}\left(\frac{Q_L^i \cdot \hat{K}_W^{iT}}{\sqrt{d_k}}\right)\hat{V}_W^i
\end{equation}


The final layer output is computed as a residual combination of the original LLaMA self-attention $A^i_L$  and both adapter branches, modulated by learned scalar gates $\lambda_L$ and $\lambda_W$: 
\begin{equation}
A^i_{WL} = A^i_L + \lambda_W \cdot \hat{A}^i_W + \lambda_L \cdot \tilde{A}^i_L
\end{equation}

The gates are initialized to $\lambda_L = 0$ and $\lambda_W = 1$: 
the former ensures the LLaMA Adapter contributes nothing at 
initialization for stable fine-tuning from the pretrained baseline, 
while the latter allows acoustic features to be injected at full 
strength from the start of training. The bottleneck matches LLaMA's 
GQA key-value dimension of 1024, yielding approximately 13.7M 
trainable parameters with both Whisper and LLaMA fully frozen.





\subsection{Three Integration Paradigms: Cascaded, Representation-based, and Multimodal Conditions }
A central question in LLM-based ASR correction is whether improvements stem from the model's language prior or from genuine acoustic grounding. To systematically compare how different modalities contribute to 
faithful disfluency transcription, we implement three integration 
paradigms within the same unified architecture, differing only in 
the information available to LLaMA.

In the \textbf{cascaded} condition (Text-only), the Fusion Adapter 
$A_W$ is disabled and LLaMA receives the 10-best hypotheses as text 
input via the prompt, with no access to the acoustic signal. This 
corresponds to existing text-only GEC (Generative Error Correction) pipelines and isolates the 
contribution of LLaMA's language prior.

In the \textbf{representation-based} condition, the 
Fusion Adapter $A_W$ is active but no hypotheses are included in 
the prompt. LLaMA receives acoustic features directly via $A_W$ 
alongside the system prompt. This probes whether acoustic grounding 
alone is sufficient to recover disfluency markers that Whisper 
suppresses, without any hypothesis-level linguistic scaffolding.

In the \textbf{multimodal} condition, LLaMA receives both the 
10-best hypotheses via the prompt and acoustic features via $A_W$, 
combining the linguistic scaffolding of the cascaded condition with 
the acoustic grounding of the \textbf{representation-based} condition.

Comparing across these three paradigms directly addresses whether 
LLaMA's language prior helps or hurts in L2 speech correction, and 
whether acoustic grounding is necessary to override the fluency bias 
that leads both Whisper and text-only LLaMA to suppress disfluency 
markers.




\subsection{Prompt Framing \& N-best Deviation Analysis}
Rather than setting decoding constraints, the generate-oriented and select-oriented framings differ by a single verb in the instruction. Generate-oriented framing asks the model to freely produce the best transcript, while select-oriented framing asks it to choose one of the 
n-best hypotheses. Because decoding remains unconstrained greedy in both conditions, select-oriented framing does not guarantee adherence to the provided hypothesis set; rather, it allows us to measure the model's tendency to follow this instruction, which we quantify via the exact-match rate between the model's output and the 
n-best hypotheses. To isolate the effect of prompt framing from decoding stochasticity, all systems use greedy decoding during inference.

Exact-match rate captures whether the model complies with the provided hypothesis set, but says nothing about the quality of outputs that fall outside it. And under generate-oriented framing, where no hypothesis set is enforced, this question of quality applies to essentially all outputs. A fundamental tension in LLM-based generative correction is that allowing the model to move beyond the 
n-best hypothesis set is a double-edged sword. Doing so may allow the model to recover information that Whisper suppresses, such as disfluency tags absent from all hypotheses; we term such cases \textbf{helpful deviations}. However, this same freedom may also lead the model to produce content unsupported by the provided hypotheses or acoustic evidence, which we term \textbf{harmful deviations}. We define these categories relative to the 
n-best hypothesis set: an output that falls outside the set but improves over the best hypothesis is scored as helpful, while an output worse than all hypotheses is scored as harmful.

\section{Experiments \& Results}
\subsection{Experimental Setup \& Evaluation Metrics}
All systems are trained with AdamW (weight decay 0.02, effective
batch size 32 via gradient accumulation), using a linear learning
rate decay from $1\times10^{-3}$ to $1\times10^{-4}$ (audio-only)
or $1\times10^{-5}$ (text-only, multimodal). Training runs for up to
10 epochs with early stopping (patience 3 epochs, min.\ improvement
0.001 on validation loss).

All systems are evaluated using three complementary metrics computed
via the official S\&I evaluation pipeline, which applies text
normalization (lowercasing, punctuation removal, and number
expansion) followed by GLM filtering and sclite alignment scoring.
Critically, all three metrics are derived from a single sclite
alignment between the full reference and hypothesis sequences. As a
result, a disfluency tag that is correctly recognized but misplaced
is not scored as correct: sclite's edit-distance alignment registers
it as one deletion (at the reference position) plus one insertion
(at the hypothesis position), penalizing both the token's presence
and its location. The three metrics are illustrated in
Table~\ref{tab:wer_illustration}.


\subsection{Results on Baseline Systems}
\begin{table*}[t]
\centering
\caption{WER (\%) on the Speak \& Improve evaluation set. S/D/I: substitution/deletion/insertion rates (\%). WER$_\text{clean}$ excludes disfluency tags; WER$_\text{full}$ includes them. WER$_\text{disf}$ is computed over \texttt{(\%hesitation\%)} and partial word tokens combined ($N \approx 8{,}253$). $^\dagger$Proposed system.}
\label{tab:main_results}
\renewcommand{\arraystretch}{1.2}
\footnotesize
\begin{tabular}{lcccccccccccccc}
\toprule
\multirow{2}{*}{\textbf{System}} & \multicolumn{4}{c}{\textbf{WER$_\text{clean}$ (\%)}} & \multicolumn{4}{c}{\textbf{WER$_\text{full}$ (\%)}} & \multicolumn{4}{c}{\textbf{WER$_\text{disf}$ (\%)}} \\
\cmidrule(lr){2-5} \cmidrule(lr){6-9} \cmidrule(lr){10-13}
 & \textbf{Tot.} & \textbf{S} & \textbf{D} & \textbf{I} & \textbf{Tot.} & \textbf{S} & \textbf{D} & \textbf{I} & \textbf{Tot.} & \textbf{S} & \textbf{D} & \textbf{I} \\
\midrule
Whisper               & 10.1 & 4.3   & 4.3   & 1.5   & 15.5 & 4.4   & 9.7   & 1.4   & 100.0     & 11.6    & 88.4    & 0.0   \\
Whisper-LoRA         & 6.2  & 4.0   & 1.2   & 1.0   & 11.1 & 4.0 & 6.1 & 1.0 & 100.0 & 17.9    & 82.1    & 0.0   \\
\textit{Oracle}   & \textit{\textbf{4.9}} & \textit{3.4} & \textit{1.1} & \textit{0.4} & \textit{9.6} & \textit{3.4} & \textit{5.9} & \textit{0.4} & \textit{100.0} & \textit{19.1} & \textit{80.9} & \textit{0.0} \\
\midrule
Cascaded Gen.              & 10.2 & 4.6   & 2.0   & 3.6   & 16.1 & 4.6 & 6.8 & 4.6 & 112.6 & 17.2    & 80.1    & 15.4   \\
Cascaded Sel.          & 9.9  & 4.7   & 2.0   & 3.2   & 16.1 & 4.8   & 6.8   & 4.5   & 117.6 & 17.0    & 79.7    & 21.0   \\
Representation-based              & 10.9 & 6.1   & 2.2   & 2.6   & 13.5 & 6.4 & 3.4 & 3.6 & 48.3  & 13.3    & 19.8    & 15.3   \\
Multimodal Gen.$^\dagger$   & 6.5 & 4.0 & 1.4 & 1.0 & \textbf{8.8} & 4.2 & 3.1 & 1.5 & \textbf{47.7} & 12.1 & 27.7 & 7.8 \\
Multimodal Sel.             & 7.3  & 4.3   & 1.2  & 1.9   & 10.5 & 4.5   & 2.8   & 3.2   & 62.1  & 14.4    & 26.4    & 21.2   \\
\bottomrule
\end{tabular}
\end{table*}

Table~\ref{tab:main_results} presents WER$_{\text{clean}}$, 
WER$_{\text{full}}$, and WER$_{\text{disf}}$ across all evaluated 
systems. As an off-the-shelf audio-native system with no L2-specific adaptation, vanilla Whisper achieves WER$_{\text{clean}}$=10.1\%,  reflecting the difficulty of L2 speech for ASR systems trained predominantly on native, fluent corpora. Whisper-LoRA achieves WER$_{\text{clean}}$=6.2\%, 
a substantial improvement over the vanilla Whisper-Large-v2 baseline, demonstrating the effectiveness of LoRA fine-tuning on L2 
learner data for content word transcription. However, even after LoRA finetuning, Whisper-LoRA 
systematically omits all disfluency tokens from its output (WER$_{\text{disf}}$=100\%) with 
substitution and deletion accounting for 17.9\% and 82.1\% of 
disfluency errors respectively and zero insertions.  Closer 
inspection reveals that the model does occasionally attempt to produce 
disfluency-like output, but consistently in malformed formats that 
sclite scores as errors rather than correct tags. For hesitations, 
observed variants include \texttt{\%hesitation\%} (29 occurrences), 
\texttt{hesitation} (9); for false 
starts, partial words are produced without the required bracketing, 
e.g.\ \texttt{hydr-} for \texttt{(hydr-)} or \texttt{pro...} for 
\texttt{(pro-)}. This confirms that Whisper-LoRA's inherent 
post-processing prior toward fluent, human-readable output persists 
even after LoRA fine-tuning on our small L2 dataset: the model 
recognizes disfluency-like events acoustically but cannot reliably 
reproduce the required annotation format. 

The Oracle, defined as the hypothesis from the 10-best list achieving 
the lowest WER$_{\text{full}}$ against the reference, achieves 
WER$_{\text{full}}$=9.6\%, outperforming the Whisper-LoRA 
output and confirming that beam search with a larger beam does capture 
useful diversity\cite{hdmole}. However, WER$_{\text{disf}}$
remains at 100\% for the Oracle, indicating that across the evaluation set, no hypothesis in the 10-best list reliably captures disfluency tags, and meaningful improvement in WER$_{\text{disf}}$ cannot be achieved through hypothesis selection alone.

\subsection{Results on Cascaded Condition}
All three systems (cascaded, representation-based, and multimodal)
are instructed via the system prompt to preserve disfluency markers. However, the cascaded system's overall
WER$_{\text{clean}}$, WER$_{\text{full}}$, and WER$_{\text{disf}}$
all degrade relative to Whisper-LoRA's fine-tuned 1-best
ASR output, indicating that cascaded LLM-based revision degrades rather than refines
the beam search's top-ranked selection, introducing additional
noise.

This degradation is largely driven by increased
insertion errors: since Whisper-LoRA's 10-best hypotheses were
generated without any such instruction, WER$_{\text{full}}$
insertion rises from 1.0\% for Whisper-LoRA to 4.6\%/4.5\% for
cascaded generate/select, and WER$_{\text{disf}}$ insertion rises
from 0.0\% to 15.4\%/21.0\%. Because the only difference between
Whisper-LoRA's hypotheses and the cascaded system's output is the
prompt instructing preservation of disfluency markers, this sharp
rise in insertions implicates the instruction itself as a likely
source of the degradation: lacking acoustic evidence for where
markers belong, the model appears to insert them speculatively
in response to the prompt, rather than leaving the input hypothesis
unchanged.

This failure persists despite the cascaded system being trained
end-to-end as a text-to-text mapping from n-best hypotheses to the
ground-truth transcription, indicating that neither the prompt
instruction nor supervised training alone is sufficient for the
model to learn disfluency-marker-preserving ASR. The prompt offers
no additional benefit beyond what the trained mapping already
provides, and the failure is not merely a matter of insufficient
guidance at inference time: without acoustic grounding, the
text-to-text signal itself does not contain the information needed
to determine disfluency placement. Taken together, these results
suggest that indiscriminately instructing a model to preserve
disfluency markers, without providing the acoustic evidence needed
to satisfy that instruction, may be actively harmful rather than
merely ineffective.


\subsection{Representation-Based Condition}

In the representation-based condition, the fusion adapter $A_W$ is active but 
no hypotheses are provided in the prompt, requiring LLaMA-3 to 
generate a transcription conditioned solely on Whisper's acoustic 
encoder states and a disfluency-aware system prompt. Despite LLaMA-3-8B-Instruct having no prior exposure 
to audio data, this condition achieves WER$_{\text{full}}$=13.5\%, 
approaching the Whisper-LoRA baseline of 11.1\% with only 13.7M 
adapter parameters mediating the acoustic signal. This result 
demonstrates that the cross-modal adapter successfully transfers 
acoustic information into the language model's representation space, 
enabling a text-only pretrained model to perform speech transcription 
at a competitive level.

The most striking finding in this condition is the dramatic 
improvement in WER$_{\text{disf}}$, which drops from 100\% to 
48.4\%. For hesitation tokens specifically, deletions fall from 6,097 
to 1,223 while insertions rise to 897, indicating that acoustic 
grounding fundamentally changes the model's behavior: rather than 
systematically suppressing all disfluency markers, the model begins 
actively attempting to place \texttt{(\%hesitation\%)} tags at 
acoustically grounded positions. Substitutions involving hesitation tags also become bidirectional, 
with the model substituting hesitation tags for content words 
(e.g.,\texttt{(\%hesitation\%)}$\rightarrow$\texttt{and}, \texttt{(\%hesitation\%)}$\rightarrow$\texttt{a}) and content words 
for hesitation tags, reflecting genuine 
uncertainty about disfluency boundaries rather than systematic suppression.

However, the improvement in WER$_{\text{disf}}$ comes at a cost to 
WER$_{\text{clean}}$, which rises from 6.2\% to 10.9\%. This 
tradeoff reflects the difficulty of acoustic-text alignment without 
hypothesis support: without n-best hypotheses to anchor content word 
transcription, the model relies entirely on the acoustic signal, 
leading to increased substitution and insertion errors on content 
words. For false starts, WER$_{\text{disf}}$=120.1\% indicates that 
partial word recovery remains difficult even with acoustic grounding, 
likely reflecting both their lower frequency in training data (14\% of all disfluency tokens) and the inherent difficulty of modeling acoustically ambiguous word-boundary truncations in the Whisper encoder.

\subsection{Results on Multimodal Condition}

The multimodal condition provides LLaMA-3 with both Whisper's 
acoustic encoder states via the fusion adapter $A_W$ and the 10-best 
hypotheses via the text prompt, combining the strengths of both 
modalities. Multimodal Gen.\ achieves WER$_{\text{full}}$=8.8\%, 
surpassing both the Whisper-LoRA baseline (11.1\%) and the n-best 
Oracle (9.6\%), making it the only experimental condition to exceed 
the Oracle. This demonstrates that the cross-modal framework is 
capable of recovering linguistically meaningful disfluency information 
that Whisper's inherent post-processing suppresses, going beyond what 
any hypothesis in the n-best list contains and establishing a new 
performance ceiling for this task. WER$_{\text{clean}}$=6.5\% is 
comparable to the Whisper-LoRA baseline of 6.2\%, demonstrating that 
the multimodal framework recovers disfluency information without 
sacrificing content word accuracy.

For disfluency recovery, WER$_{\text{disf}}$=47.7\% represents a 
51.6\% relative reduction from the baseline of 100\%. Hesitation 
recovery improves substantially (WER$_{\text{disf}}$=39.8\%), driven 
by a large reduction in deletions and an increase in correct 
insertions of \texttt{(\%hesitation\%)} tags. False start recovery 
remains challenging (WER$_{\text{disf}}$=98.5\%), consistent with 
the pattern observed across all conditions and reflecting the 
inherent difficulty of partial word detection.


The multimodal condition addresses the limitations of both preceding paradigms: unlike the cascaded condition, acoustic grounding enables disfluency recovery beyond the hypothesis set; unlike the representation-based condition, n-best hypotheses anchor content word transcription. The two information streams are therefore complementary rather than redundant, though n-best hypotheses can also propagate content word errors into the multimodal output. This synergy is precisely what Whisper alone cannot achieve: its decoder discards disfluency markers even when acoustic evidence is present, while LLaMA can act directly on those signals via the Fusion Module. 


\begin{table*}[H]
\centering
\caption{WER$_\text{full}$ (\%) by CEFR proficiency level on the Speak \& Improve evaluation set. \textbf{Oracle} (10-best) represents the upper bound obtained by selecting the best hypothesis from Whisper-Large-v2-LoRA's 10-best output. $^\dagger$Proposed system.}
\label{tab:proficiency_wer}
\renewcommand{\arraystretch}{1.2}
\begin{tabular}{lccccc}
\toprule
\textbf{System} & \textbf{A2} & \textbf{B1} & \textbf{B2} & \textbf{C1} & \textbf{Avg} \\
 & \textbf{(N=338)} & \textbf{(N=2638)} & \textbf{(N=3266)} & \textbf{(N=901)} & \textbf{(N=7143)} \\
\midrule
Whisper-Large-v2              & 23.7 & 18.9 & 14.2& 11.6& 15.5\\
Whisper-Large-v2-LoRA         & 17.1 & 14.1 & 9.9  & 8.4  & 11.1 \\
\textit{Oracle (10-best)}     & \textit{14.8} & \textit{11.9} & \textit{8.7} & \textit{7.6} & \textit{9.6} \\
\midrule
Text-only Gen.                & 20.2& 21.4& 14.7& 10.2& 16.1 \\
Text-only Sel.                & 26.6& 19.8& 15.1& 10.8& 16.1 \\
Audio-only                    & 19.4 & 16.1& 12.5& 10.8 & 13.5\\
Multimodal Gen.$^\dagger$     & \textbf{14.8} & \textbf{10.7} & \textbf{8.1} & \textbf{6.7} & \textbf{8.8} \\
Multimodal Sel.               & 21.3& 12.9& 9.5& 7.3& 10.5 \\
\bottomrule
\end{tabular}
\end{table*}


\subsection{Prompt Framing and N-best Deviation Analysis}
\label{sec:hallucination}


Beyond measuring whether generation freedom affects overall
WER, we ask a more targeted question: how faithfully does the
model follow its prompt instruction? We compare two prompting
strategies, generate and select, across the cascaded and multimodal
conditions (the representation-based condition uses a direct
transcription prompt and is therefore excluded from this analysis).
Under generate framing, LLaMA is instructed to freely produce the
best transcript; under select framing, it is instructed to choose
one of the n-best hypotheses. Critically, we do not enforce
constrained decoding under select framing, so the model is free to
deviate from the provided candidates despite being instructed not
to. This lets us treat exact-match rate between the model's output
and the n-best hypotheses as a direct measure of instruction-following
fidelity, rather than an artifact of the decoding constraints
themselves.


Exact-match rates confirm that select-oriented instructions only 
partially achieve their intended effect: the model's output matches 
one of the n-best hypotheses in 80.8\%/82.4\% of cases under 
cascaded select/generate, and only 54.1\%/53.2\% under multimodal 
select/generate. The small select/generate gaps within each modality 
($<$2~pp) indicate that the choice of instruction verb has limited 
effect on the model's tendency to remain within the hypothesis set; 
adherence is instead governed primarily by modality, dropping 
substantially once acoustic features are introduced.

To assess whether these deviations from the n-best set are beneficial or harmful, we report helpful and harmful deviation rates across the full evaluation set: outputs are scored as helpful if they improve over the best n-best hypothesis and harmful if they underperform every hypothesis in the set. We emphasize that underperforming the entire n-best set is not necessarily evidence of acoustically ungrounded generation; we therefore treat these rates as performance-based proxies for beneficial and harmful deviation rather than direct measures of hallucination. Helpful/harmful rates are 12.1\%/7.3\% for \textbf{Cascaded Sel.}, 11.9\%/6.9\% for \textbf{Cascaded Gen.}, 32.8\%/3.9\% for \textbf{Multimodal Sel.}, and 34.2\%/3.6\% for \textbf{Multimodal Gen.} \textbf{Multimodal} input roughly triples the rate of outputs that outperform the best n-best hypothesis while roughly halving the rate of outputs that underperform the entire set, indicating that acoustic grounding shifts the model's deviations from the hypothesis set in a predominantly beneficial direction.



\section{Conclusion}
We investigate three paradigms for integrating LLMs with speech 
foundation models for faithful disfluency-aware L2 speech 
transcription: cascaded, representation-based, and multimodal. 
Our results show that acoustic grounding is the key mechanism for 
disfluency recovery: the cascaded approach fails to improve upon 
the Whisper-LoRA baseline, while the representation-based approach 
successfully recovers disfluency tags despite no prior exposure to 
audio data, though at the cost of content word accuracy. The 
multimodal approach resolves this tradeoff, surpassing both the 
baseline and the n-best oracle with a WER of 8.8\% and reducing 
disfluency tagging WER by 51.6\% relative. N-best deviation analysis further reveals that acoustic grounding reduces harmful deviations while increasing helpful ones beyond the hypothesis set. 

\section*{Acknowledgment}
This research was supported in part by Lilly Endowment, Inc., through its support for the Indiana University Pervasive Technology Institute.

\section*{AI-Generated Content Disclosure}
Claude (Anthropic) was used to assist with language editing and
proof-reading of selected passages, and with code development.
All technical content, experimental design, analysis, and conclusions
were developed by the authors. The authors reviewed and verified all
AI-assisted code and take full responsibility for its correctness.
No AI-generated figures or images are included in this work.

\bibliographystyle{IEEEtran}
\bibliography{references}

\end{document}